\pdfoutput=1
\documentclass[sigconf,pbalance]{acmart}

\graphicspath{{figures/}}

\copyrightyear{2027}
\acmYear{2027}
\setcopyright{cc}
\setcctype{by}
\acmConference[KDD '27]{Proceedings of the 33rd ACM SIGKDD Conference on Knowledge Discovery and Data Mining V.1}{August 01--05, 2027}{San Jose, CA, USA}
\acmBooktitle{Proceedings of the 33rd ACM SIGKDD Conference on Knowledge Discovery and Data Mining V.1 (KDD '27), August 01--05, 2027, San Jose, CA, USA}
\acmDOI{10.1145/3862868.3871551}
\acmISBN{979-8-4007-3134-1/2027/08}
\input{generated/numbers}

\newcommand{\artifactlink}{\url{https://github.com/Vivianmxmf/pcpbench}, archived on Zenodo as
  \href{https://doi.org/10.5281/zenodo.24203939}{doi:10.5281/zenodo.24203939}}

\title{pcpbench: A Benchmark for Per-Class Conformal Coverage under Distribution Shift}

\author{Weijia Han}
\affiliation{%
  \institution{University of Washington}
  \city{Seattle}
  \state{WA}
  \country{USA}
}
\email{wh73@uw.edu}
\orcid{0009-0000-8300-6691}
\author{Lisha Qu}
\affiliation{%
  \institution{University of Washington}
  \city{Bothell}
  \state{WA}
  \country{USA}
}
\email{lishaq@uw.edu}
\orcid{0009-0001-5393-6991}

\begin{document}
\begin{abstract}
A classifier can include the correct label in 90\% of its prediction sets while
frequently leaving out one true class. Under distribution shift, these misses can
matter even when overall coverage looks adequate. Yet the lowest observed class
coverage also depends on the number of classes and the number of examples per
class. We introduce \textbf{pcpbench}, a benchmark that compares six calibration methods
across 82 shift conditions. It compares worst-class coverage with a matched
reference for the same class count and per-class sample sizes and reports
prediction-set size alongside coverage. Source-Mondrian calibrates a separate
threshold for each class on source data and stays within the reference band
across all \crn{derived.no_shift.n_distinct} settings without shift. Applying these
source thresholds to shifted CIFAR-100 data at 100 classes places its worst-class
coverage below the band in \crn{ksweep_all.K100.mondrian.n_below} of
\crn{ksweep_all.n_caches} condition--backbone pairs. This comparison supports a
loss of class-conditional coverage when source thresholds are transferred to
shifted data. The score comparison further shows that higher coverage can come
with prediction sets containing a large share of the labels. pcpbench evaluates
these coverage gains alongside set size and target-label access to assess how
much they help narrow down plausible labels.

\end{abstract}

\maketitle

\begin{figure*}[t]
\centering
\includegraphics[width=\textwidth]{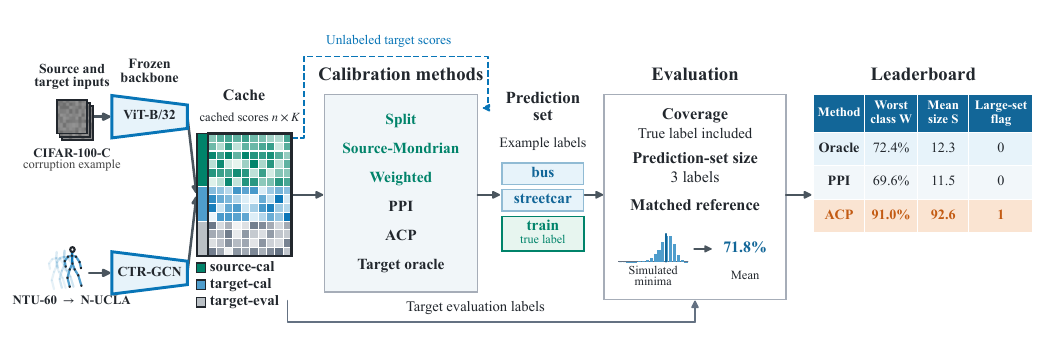}
\Description{Image and skeleton inputs are scored by frozen backbones.
The scores are split into source calibration, target calibration, and target
evaluation. Calibration methods use the inputs they can access. Unlabeled
target scores can reach fitting where allowed, while evaluation labels go
directly to measurement. Green links the source calibration split to Split,
Source-Mondrian, and Weighted. The green train box marks the true label within
an illustrative three-label prediction set. A miniature histogram shows the
simulated minimum class coverages under valid per-class calibration for
100 classes with 50 calibration and 50 evaluation examples per class.
An arrow leads from the simulated minima to their mean of 71.8 percent.
The example rows show measured worst-class coverage and mean set size for the
target oracle, PPI, and ACP. ACP is flagged for retaining over 90 percent of labels.}
\caption{Benchmark workflow. The train example is illustrative. The reference
histogram shows worst-class coverage under valid per-class calibration with
matched sample sizes. Leaderboard rows use CIFAR-100 contrast severity three
with 50 target labels per class. A flag of one marks a large prediction set.}
\label{fig:arch}
\end{figure*}

\section{Introduction}
\label{sec:intro}

Consider a manufacturing line where cameras photograph finished parts for an
inspector to check for surface defects, such as scratches, cracks, or
contamination. When an image is ambiguous, a classifier can suggest several
candidate defect types. The inspector uses this list to guide a closer review
and decide whether the part needs rework. A useful list includes the actual
defect and keeps the number of possibilities manageable.

Conformal prediction uses labeled calibration examples to turn a classifier's
scores into such prediction sets. When the calibration and future examples are
exchangeable, split conformal prediction gives a finite-sample guarantee on
coverage averaged across examples
\citep{vovk2005algorithmic,papadopoulos2002inductive}.
In the previous example, calibration images might be collected under one lighting and
camera setup. Changes in illumination, focus, or contrast during deployment
can alter a defect class's score distribution and undermine the coverage guarantee.

However, an adequate average can hide a class that is frequently missed. Suppose ten
classes are equally common, nine have 95\% coverage, and one has 45\% coverage.
Overall coverage is exactly 90\%. If that last class is a crack that requires
repair, the list can frequently omit a defect the inspector needs to identify.
Mondrian conformal
prediction addresses this by calibrating a separate threshold for each class
\citep{vovk2013conditional}. When labels are scarce for individual classes,
clustered conformal prediction pools calibration examples from classes with
similar scores \citep{ding2023classconditional}.

Robustness benchmarks make it possible to compare models under common shifts.
ImageNet-C standardizes image corruptions, and WILDS collects naturally occurring
shifts across settings such as camera locations and hospitals
\citep{hendrycks2019benchmarking,koh2021wilds}.
For conformal prediction, \citet{kasa2023empirically} document coverage losses
under shift and per-class failures on long-tailed data.
\citet{thopalli2025grouppartitioning} compare grouping methods by prediction-set
size and average class coverage error on heterogeneous image datasets.
These studies motivate measuring the least-covered class when a calibrator
is transferred from a source domain to a shifted target.

Our evaluation therefore aims to distinguish coverage losses under shift from
the sampling variation expected at a given class count and sample size.
Estimates based on few examples per class are noisy. Adding classes increases
the chance of observing a low minimum even under valid per-class calibration.
This motivates our matched reference. To assess whether a remedy is useful,
we also examine its prediction-set size and target-label requirements.

We introduce \textbf{pcpbench} to address these evaluation needs
(Figure~\ref{fig:arch}). The benchmark compares six calibration methods on
shared classifier scores across 82 conditions spanning image corruptions and
shifts in skeleton action recognition. It compares worst-class coverage with
the expected minimum of a valid per-class calibrator at the same class count
and sample sizes. A per-class oracle fitted on labeled target examples checks
this reference. The benchmark reports prediction-set size and target-label
access alongside coverage.

Across the CIFAR-100 corruption grid, source per-class calibration leaves the
least-covered class below the matched reference band in most cases. Our remedy
comparisons show that higher coverage can come at the cost of much larger
prediction sets or additional labeled target data.

\section{Background and Related Work}
\label{sec:related}

\subsection{Prediction Sets and Coverage}

A prediction set $C(X)$ contains the labels a classifier considers plausible for
input $X$. It covers the example when the true label $Y$ belongs to $C(X)$.
\emph{Marginal coverage} is the probability of coverage over all examples.
\emph{Class-conditional coverage} is the probability of coverage among examples
whose true class is $k$. The two are related by
\begin{equation}
\Pr\{Y\in C(X)\}
=\sum_{k=1}^{K}\Pr(Y=k)\Pr\{Y\in C(X)\mid Y=k\}.
\label{eq:coverage-identity}
\end{equation}
A class that occurs infrequently receives little weight in marginal coverage
even if the model often misses it. Split conformal prediction targets marginal
coverage \citep{vovk2005algorithmic,papadopoulos2002inductive,lei2018distributionfree}.
Mondrian conformal prediction can calibrate separate thresholds by class
\citep{vovk2013conditional}; clustered conformal prediction shares calibration
data among related classes \citep{ding2023classconditional}. Whether these
thresholds retain their coverage after deployment depends on how the calibration
and evaluation data are related.

\subsection{Calibration Under Distribution Shift}

Calibration uses labeled examples to choose a threshold for the scores that
determine which labels enter each prediction set. Split conformal coverage
relies on exchangeability, meaning that the relevant calibration and evaluation
scores can be interchanged in distribution. A class-conditional guarantee needs
the corresponding property within each class. We call the original calibration
domain the \emph{source} and the evaluation domain the \emph{target}. A shift such
as image blur can change the score distribution within a class and make a source
threshold perform poorly on the target.

Existing approaches respond in different ways. Weighted conformal prediction
reweights source examples toward the target \citep{tibshirani2019conformal}.
Prediction-powered inference combines predicted labels with true labels
\citep{angelopoulos2023predictionpowered}. Audited conformal prediction uses
labeled target data to estimate when the classifier is correct
\citep{sesia2026audited}. The score also affects which labels enter the set.
The least ambiguous set-valued classifier (LAC) scores each label using its
predicted probability \citep{sadinle2019least}. Adaptive prediction sets (APS)
use cumulative probability after sorting labels \citep{romano2020classification}.
Because shift can affect classes differently and a method can improve coverage
by retaining more labels, both class-conditional coverage and prediction-set
size matter to the comparison.

\subsection{Evaluating Class-Conditional Coverage Under Shift}

Robustness benchmarks specify common shifts and often compare classifier
accuracy or calibration \citep{hendrycks2019benchmarking,koh2021wilds,ovadia2019trust}.
\citet{kasa2023empirically} transfer thresholds from the original ImageNet
validation data to shifted datasets. In the corruption experiments of
\citet{thopalli2025grouppartitioning}, calibration and evaluation are drawn from
the same mixture of original and shifted data. Their class coverage gap averages
absolute deviations from the nominal target over classes. In contrast,
\textbf{pcpbench} focuses on the least-covered class, using a reference matched to
class count and per-class sample sizes to account for finite-sample variation.
It also records each method's access to labeled target data, making the data
requirements of coverage gains explicit.

\section{Benchmark Design and Evaluation}
\label{sec:benchmark}

The benchmark fixes the classifier scores and evaluation split for each
comparison. We describe the shift conditions, the information each method can
use, and the measures used to compare the prediction sets.

\subsection{Shift Conditions and Data Splits}
\label{sec:splits}

A \emph{shift condition} specifies a dataset and a shift. The leaderboard
covers 40 image corruption conditions each for CIFAR-10 and CIFAR-100
\citep{krizhevsky2009learning} and two skeleton action conditions.
The image conditions cross eight corruptions with five severity levels and
use zero-shot OpenCLIP ViT-B/32 scores
\citep{dosovitskiy2021image,radford2021learning,cherti2023reproducible}.
We generate the corruptions using the ImageNet-C severity settings, which are
stronger than those in the published CIFAR-C files. CIFAR-10-C and CIFAR-100-C
denote these regenerated conditions throughout. The two skeleton conditions
use CTR-GCN \citep{chen2021channelwise}: NTU-60 with disjoint subjects
\citep{shahroudy2016ntu}, and NTU-60 to Northwestern-UCLA with a different sensor
and action dataset \citep{wang2014cross}. A \emph{leaderboard row} is one method
on one condition, so the leaderboard has 492 rows. The separate
CIFAR-100 class-count study crosses the 40 corruption conditions with ViT-B/32
and ViT-L/14. An additional ImageNet-1k study uses $K=1000$
\citep{deng2009imagenet,russakovsky2015imagenet}, with its split sizes specified in
Section~\ref{sec:controlled}.

We store the scores of each frozen backbone once. The source calibration set
supplies labeled source examples. For each random seed, we split target
examples within each class into disjoint \emph{target calibration} and
\emph{target evaluation} sets. The target calibration set supplies labels to
methods that use target labels. We measure coverage and prediction-set size on
the target evaluation set, whose labels are reserved for evaluation. Weighted
and PPI may also use unlabeled target scores, including scores from the target
evaluation set.

\subsection{Calibration Methods and Target-Label Access}
\label{sec:methods}

Table~\ref{tab:methods} summarizes the six calibration methods. For example,
Source-Mondrian includes a label $k$ in $C(x)$ when its score $s(x,k)$ is at
most $q_k$, the threshold calibrated from source examples of class $k$.
Split uses a common threshold, and Weighted reweights source calibration
examples using unlabeled target scores. Our PPI adaptation estimates class thresholds from
pseudo-labels and uses labeled target data to correct them when
available. PPI uses the full target calibration set on the leaderboard, zero
target labels in the class-count study, and the budget shown in
Section~\ref{sec:labels}.

\begin{table}[t]
\caption{Calibration methods and target-label access. The unlabeled scores column records access during fitting. Source labels for PPI support its fallback threshold.}
\label{tab:methods}
\centering
\small
\setlength{\tabcolsep}{2.5pt}
\begin{tabular}{@{}llllll@{}}
\toprule
& & \multicolumn{2}{c}{Labels} & Unlabeled & \\
\cmidrule(lr){3-4}
Method & Threshold & Source & Target & scores & Score \\
\midrule
Split & Shared & Yes & No & No & LAC \\
Source-Mondrian & Per class & Yes & No & No & LAC \\
Weighted & Shared & Yes & No & Yes & LAC \\
PPI & Per class & Yes & Varies & Yes & LAC \\
ACP & Shared & Yes & Audit & No & Audited APS \\
Target oracle & Per class & No & Yes & No & LAC \\
\bottomrule
\end{tabular}
\end{table}

Our multiclass adaptation of ACP fits its audit with labeled target examples
and estimates its shared threshold with source labels. It uses its own audited
APS score and breaks ties randomly. The \emph{target oracle} applies per-class
calibration to labeled target calibration examples and is scored separately
on the target evaluation set. We use it as an empirical check of the matched
reference. Each method produces a prediction set for the same evaluation
examples.

\begin{table}[t]
\caption{Matched references for worst-class coverage. SD is the standard
deviation of worst-class coverage over \crn{floor.reps} reference simulations.
Target oracle averages use the five selected CIFAR-100 conditions or the
ImageNet-1k grid.}
\label{tab:reference}
\centering\footnotesize
\setlength{\tabcolsep}{3pt}
\begin{tabular}{@{}lrrrrr@{}}
\toprule
Study & $K$ & Cal/Eval & $r$ & SD & Target oracle \\
\midrule
CIFAR-100 sweep & 10 & 50/50 & $0.800$ & $0.049$ & $0.798$ \\
CIFAR-100 sweep & 25 & 50/50 & $0.765$ & $0.045$ & $0.770$ \\
CIFAR-100 sweep & 50 & 50/50 & $0.740$ & $0.043$ & $0.742$ \\
CIFAR-100 sweep & 100 & 50/50 & $0.718$ & $0.040$ & $0.724$ \\
ImageNet-1k & 1000 & 25/25 & $0.558$ & $0.055$ & $0.559$ \\
 
\bottomrule
\end{tabular}
\end{table}

\subsection{Coverage and Prediction-Set Size}
\label{sec:metrics}

We evaluate coverage and prediction-set size for each method using the
following procedure.

\begin{enumerate}
\item Fix the shift condition, backbone, and data split, and select a calibration
method.
\item Fit the method using its permitted data and generate a set $C_i$ for each
evaluation example.
\item Measure coverage using the true labels $y_i$ and record prediction-set size.
\item Compare worst-class coverage with the matched reference and flag large
prediction sets, retaining flagged rows in the leaderboard.
\end{enumerate}

With $N$ evaluation examples and $N_k$ examples of class $k$, let
$I_i=\mathbf{1}\{y_i\in C_i\}$. We report empirical marginal coverage $M$,
class-conditional coverage $\widehat c_k$, and worst-class coverage $W$:
\begin{align}
M &= \frac{1}{N}\sum_{i=1}^{N} I_i, &
\widehat c_k &= \frac{1}{N_k}\sum_{i:y_i=k} I_i, \\
W &= \min_{k:N_k>0}\widehat c_k. &&
\label{eq:worst}
\end{align}
We also report the fraction of observed classes with $\widehat c_k$ below
the nominal coverage level $1-\alpha=0.90$. The mean prediction-set size is
$S=N^{-1}\sum_i |C_i|$, and the normalized prediction-set size is $R=S/K$.

A leaderboard row averages ten seeds. To highlight coverage obtained with large
sets, the \emph{large-set rule} flags a row when
$R\geq0.90$ or when $R\geq0.60$ and $M\geq0.95$, using the unrounded values.

Low worst-class coverage can also reflect sampling variation, especially with
many classes or few examples per class. The matched reference defined next
accounts for this variation when assessing coverage losses.

\subsection{Matched Reference and Worst-Class Coverage Gap}
\label{sec:reference}

Valid per-class calibration targets coverage in repeated use. A finite
evaluation sample can still give different coverage estimates for different
classes, and taking the minimum selects the lowest of these fluctuations.
More classes provide more opportunities for a low estimate, while the number
of calibration and evaluation examples per class determines its sampling
variation. We therefore compare the observed minimum with what valid
calibration would produce under the same evaluation design.

The \emph{matched reference} is the expected worst-class coverage under valid
per-class split conformal calibration at the same class count and per-class
calibration and evaluation sizes. Assuming exchangeable continuous scores
within classes and independence across classes, we define
\begin{equation}
 r=r(K,n_{\mathrm{cal}},n_{\mathrm{eval}})=\mathbb E_{\mathrm{ref}}[W],
 \qquad G=W-r .
\label{eq:gap}
\end{equation}

To compute $r$, we use the finite-sample coverage law for a valid class
threshold. Under the reference assumptions, the number of covered evaluation
examples in one class follows a beta-binomial distribution. This accounts for
randomness in both the calibrated threshold and the evaluation sample. We draw
one coverage value per class, take the minimum across classes, and average
these minima over repeated draws. The \crn{floor.reps}-draw estimates in
Table~\ref{tab:reference} agree with the closed-form expectation within
$\crn{derived.reference.closed_form_gap_bound}$. Appendix~\ref{app:reference}
gives the derivation and the calculation for unequal class sample sizes.

At the CIFAR-100 study's calibration and evaluation sizes of 50 examples per
class, $r$ declines from $\crn{floor.k_sweep.K10.floor_mean}$ at $K=10$ to
$\crn{floor.k_sweep.K100.floor_mean}$ at $K=100$ (Table~\ref{tab:reference}).
This decrease occurs under valid calibration. The nominal coverage target
remains $1-\alpha$ for each class, while $r$ describes the expected minimum
measured on finite samples. We call $G$ the \emph{worst-class coverage gap}.
Negative $G$ places the observation below this matched expectation.

A \emph{reference band} gives the range of sampling variation expected around
$r$. In the class-count study, we compare each condition--backbone pair's
five-seed mean with this range (Table~\ref{tab:bands}). The target oracle
provides an empirical check of the reference on target data before we
interpret the coverage of thresholds transferred from the source.

\section{Results}
\label{sec:findings}

We first compare transferred source calibration with the target oracle under
image corruptions, using CIFAR-100 and ImageNet-1k. We then vary the set of
classes within CIFAR-100 to understand how the coverage gap changes. Finally,
we compare scoring rules and target-label budgets in terms of both coverage
and prediction-set size.

\subsection{Worst-Class Coverage Under Image Corruptions}
\label{sec:controlled}

\begin{figure*}[!t]
\centering
\includegraphics[width=\textwidth]{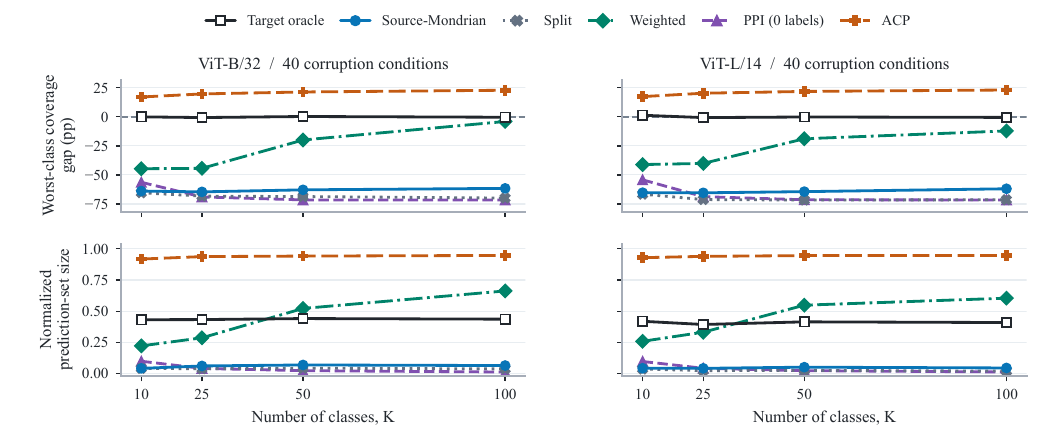}
\Description{Four line panels. Columns show ViT-B/32 and ViT-L/14. The top
row gives worst-class coverage minus the matched reference and the bottom
row gives normalized prediction-set size over four class counts.}
\caption{Worst-class coverage gaps and prediction-set size across the full
CIFAR-100 corruption grid. Each backbone column averages its 40 conditions.
Each point averages five per-seed means. The top panels use percentage points.
The dashed zero line is the matched
reference. PPI uses zero target labels.}
\label{fig:controlled}
\end{figure*}

For each of the \crn{ksweep_all.n_caches} shift condition--backbone pairs, we
draw class subsets independently at $K=10,25,50,100$. At each $K$ we keep the
condition and backbone fixed, restrict the score columns and data to the
selected classes, and use 50 source calibration and 50 evaluation examples per
class. ACP and the target oracle use a separate labeled target calibration
set of 50 examples per class. PPI has zero target labels in this study.
Figure~\ref{fig:controlled} shows the worst-class coverage gap and normalized
prediction-set size.

The target oracle stays close to the matched reference on both backbones.
Table~\ref{tab:bands} gives the number of condition--backbone pairs below the
band at $K=100$. The smallest prediction sets often leave large worst-class
coverage gaps. Weighted moves closer to the reference as its sets grow, and
ACP exceeds the reference with sets that include a large share of the labels.

\begin{table}[t]
\caption{Worst-class coverage relative to the reference bands. The shift
column counts five-seed means at $K=100$ below the matched reference by more
than two reference standard errors of a five-seed mean. The no-shift column
uses ten-seed means and the bands indicated in that column.}
\label{tab:bands}
\centering
\small
\setlength{\tabcolsep}{3pt}
\begin{tabular}{@{}lll@{}}
\toprule
Method & Below under shift & No shift \\
\midrule
Source-Mondrian & \crn{ksweep_all.K100.mondrian.n_below}/\crn{ksweep_all.n_caches}
  & \crn{derived.no_shift.mondrian.n_within_two_se}/\crn{derived.no_shift.n_distinct} within ($2\,\mathrm{SE}$) \\
Split & \crn{ksweep_all.K100.split.n_below}/\crn{ksweep_all.n_caches}
  & \crn{derived.no_shift.split.n_below_two_sd}/\crn{derived.no_shift.n_distinct} below ($2\,\mathrm{SD}$) \\
PPI (zero labels) & \crn{ksweep_all.K100.ppi.n_below}/\crn{ksweep_all.n_caches}
  & --- \\
Weighted & \crn{ksweep_all.K100.weighted.n_below}/\crn{ksweep_all.n_caches} & --- \\
ACP & \crn{ksweep_all.K100.acp.n_below}/\crn{ksweep_all.n_caches} & --- \\
Target oracle & \crn{ksweep_all.K100.oracle.n_below}/\crn{ksweep_all.n_caches}
  & \crn{derived.no_shift.oracle.n_within_two_se}/\crn{derived.no_shift.n_distinct} within ($2\,\mathrm{SE}$) \\
\bottomrule
\end{tabular}
\end{table}

We split source examples into disjoint calibration and evaluation sets to
measure coverage without shift (Appendix~\ref{app:noshift}). Source-Mondrian
stays within its reference band without shift and falls below it on most
shifted pairs.
This pattern supports a loss of class-conditional coverage when Source-Mondrian
transfers its thresholds to shifted data. Split already falls below a wider band
without shift, consistent with its marginal calibration target. The counts
describe the evaluated conditions, which share source data and test images
within each backbone.

\begin{figure*}[!t]
\centering
\includegraphics[page=1,width=\textwidth]{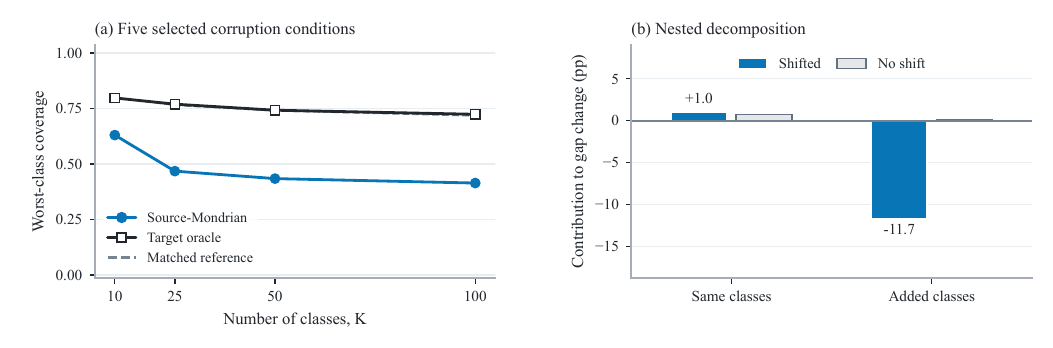}
\Description{A line plot shows the lowest observed class coverage over four
class counts. Grouped vertical bars show the contributions of the same and
added classes under shift and without shift.}
\caption{Selected corruption conditions and nested decomposition.
(a) Worst-class coverage on five selected ViT-B/32 conditions from the
five-seed class-count study. (b) Contributions to the change in Source-Mondrian's
worst-class coverage gap from 10 to 100 classes, from the
\crn{nested.n_seeds}-seed nested study. The no-shift bars use the same nested
design on source data.}
\label{fig:nested}
\end{figure*}

To examine the same interpretation in a larger label space, we also evaluate
\crn{derived.imagenet.oracle.n_cells} ImageNet-1k condition--backbone pairs at
$K=1000$. Clean validation images provide the source data and their corrupted
copies provide the target data. We use ViT-B/32 and ViT-L/14 scores, with 50 source
calibration examples per class and disjoint target calibration and evaluation
sets of 25 examples per class. PPI uses the full target calibration set here.
Table~\ref{tab:imagenet-main} reports the six
methods using the target-label access in Table~\ref{tab:methods}.

\begin{table}[t]
\caption{ImageNet-1k results averaged over
\crn{derived.imagenet.oracle.n_cells} condition--backbone pairs at $K=1000$.
$M$ is marginal coverage, $W$ worst-class coverage, and $S$ mean prediction-set
size. The matched target-oracle reference is
$r=\crn{floor.imagenet1k.K1000.floor_mean}$.}
\label{tab:imagenet-main}
\centering\small
\begin{tabular*}{\columnwidth}{@{\extracolsep{\fill}}lrrr@{}}
\toprule
Method & $M$ & $W$ & $S$ \\
\midrule
Split & $\crn{derived.imagenet.split.marginal}$ & $\crn{derived.imagenet.split.worst_class}$ & $\crn{derived.imagenet.split.mean_set_size}$ \\
Source-Mondrian & $\crn{derived.imagenet.mondrian.marginal}$ & $\crn{derived.imagenet.mondrian.worst_class}$ & $\crn{derived.imagenet.mondrian.mean_set_size}$ \\
Weighted & $\crn{derived.imagenet.weighted.marginal}$ & $\crn{derived.imagenet.weighted.worst_class}$ & $\crn{derived.imagenet.weighted.mean_set_size}$ \\
PPI & $\crn{derived.imagenet.ppi.marginal}$ & $\crn{derived.imagenet.ppi.worst_class}$ & $\crn{derived.imagenet.ppi.mean_set_size}$ \\
ACP & $\crn{derived.imagenet.acp.marginal}$ & $\crn{derived.imagenet.acp.worst_class}$ & $\crn{derived.imagenet.acp.mean_set_size}$ \\
Target oracle & $\crn{derived.imagenet.oracle.marginal}$ & $\crn{derived.imagenet.oracle.worst_class}$ & $\crn{derived.imagenet.oracle.mean_set_size}$ \\
\bottomrule
\end{tabular*}
\end{table}

The target oracle's mean worst-class coverage is
$\crn{derived.imagenet.oracle.worst_class}$, close to the matched reference
$\crn{floor.imagenet1k.K1000.floor_mean}$ for 25 calibration and 25 evaluation
examples per class. This provides a second check that a valid calibrator can
have a low empirical minimum in a large label space. Source-Mondrian has much
lower mean worst-class coverage, while Split leaves at least one class
uncovered in all \crn{derived.imagenet.split.n_zero_worst} pairs despite
mean marginal coverage of $\crn{derived.imagenet.split.marginal}$.

The same table also shows why coverage needs to be read alongside set size.
ACP has the highest worst-class coverage, but retains an average of
$\crn{derived.imagenet.acp.mean_set_size}$ labels per example, compared with
$\crn{derived.imagenet.oracle.mean_set_size}$ for the target oracle. PPI uses
smaller sets than the oracle and has lower worst-class coverage. These results
extend the coverage and set-size comparison to ImageNet-1k. The full metrics
and the supplementary clustered result are in Appendix~\ref{app:imagenet}.

To understand how adding classes affects coverage beyond the matched
reference, we next examine the CIFAR-100 class-count study in more detail.
Many conditions already have near-zero worst-class coverage at ten classes,
so we focus on five selected conditions with measurable coverage.

\subsection{How the Gap Changes as Classes Are Added}
\label{sec:nested-results}

\begin{figure*}[!t]
\centering
\includegraphics[width=\textwidth]{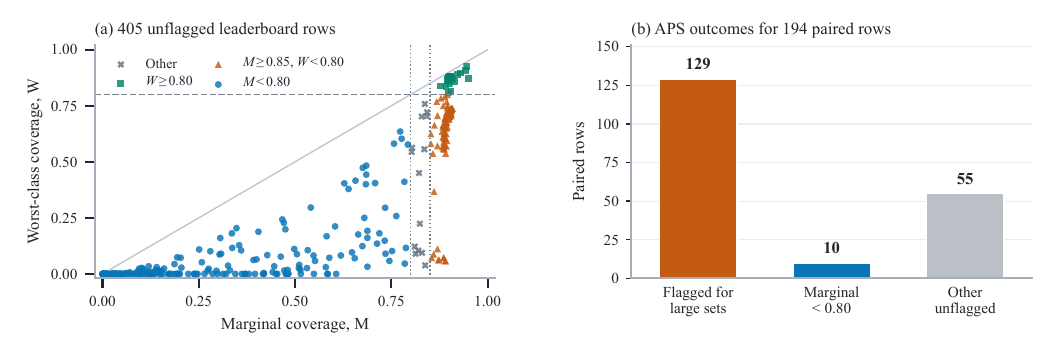}
\Description{A scatterplot places marginal coverage on the horizontal axis
and worst-class coverage on the vertical axis. Three vertical bars show how
the paired rows with low marginal coverage under LAC are classified under APS.}
\caption{Coverage and prediction-set size under LAC and APS.
(a) Each point is an unflagged leaderboard row. The dashed horizontal cutoff
is $W=0.80$ and the dotted vertical cutoffs are $M=0.80$ and $M=0.85$.
(b) APS outcomes for the \crn{aps.regime_b.n_rows_with_twin} paired rows with
$M<0.80$ under LAC. The bars use disjoint categories and exclude ACP, which
uses its native audited APS score.}
\label{fig:regime}
\end{figure*}

We selected ViT-B/32 contrast severities one, two, and three and brightness
severities one and three after inspecting the earlier results.
Of \crn{derived.selection.n_vitb_caches} conditions, \crn{derived.selection.n_qualifying}
had nonzero mean worst-class coverage for both Split and Source-Mondrian at
$K=10$. Figure~\ref{fig:nested}(a) shows Source-Mondrian and the target oracle on
the five selected conditions. The target oracle follows the reference while
Source-Mondrian falls further below it.

The independent class subsets can contain different classes at each $K$. In
the nested design, the original ten classes remain in the hundred-class problem
and retain the same calibration and evaluation examples. We first measure
how the minimum over those ten classes changes. We then measure how including
the other classes changes the minimum, accounting for the decrease expected
from the matched reference alone (Appendix~\ref{app:nested}).

For Source-Mondrian, the contribution from the original classes is close to
zero on average. The added classes account for most of the widening
(Figure~\ref{fig:nested}(b)).
The contrast conditions account for most of that contribution. The
no-shift terms are close to zero. These results describe the selected conditions.
The full-grid analysis in Appendix~\ref{app:nested} shows where coverage near
zero limits this comparison. We next ask how changing the score affects
marginal coverage and prediction-set size.

\subsection{Coverage and Prediction-Set Size on the Leaderboard}
\label{sec:regimes}

The large-set rule flags \crn{thresholds.default_counts.demoted} of the 492
leaderboard rows. Figure~\ref{fig:overview} shows the full leaderboard by method
and condition. Figure~\ref{fig:regime}(a) plots the remaining
\crn{thresholds.default_counts.non_demoted}. It uses $M$ and $W$ cutoffs to
group the rows descriptively. A fixed $W$ cutoff has different implications
at different class counts. For example, the CIFAR-100 target oracle rows fall
in the high-marginal, low-worst-class group even though nearly all of them are
within the matched reference band (Appendix~\ref{app:board}).

Low marginal coverage is the largest group in panel~(a). For the selected
pairs, changing from LAC to APS reduces the number with low marginal coverage,
and many now trigger the large-set rule (panel~(b)). The same conditions can
therefore present visibly different coverage and set-size trade-offs depending
on the score. Appendix~\ref{app:board} reports the full paired score comparison.

\begin{figure}[t]
\centering
\includegraphics[width=\columnwidth]{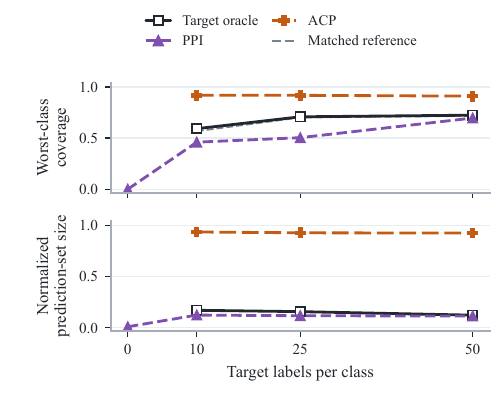}
\Description{Two line panels show worst-class coverage and normalized
prediction-set size against labels per class. The upper panel shows a matched
reference at budgets of 10, 25, and 50.}
\caption{Target-label budget on CIFAR-100 contrast severity three, $K=100$.
Each point is a mean over ten seeds. The dashed line is
the matched reference at the corresponding budget.}
\label{fig:labelcost}
\end{figure}

The prominence of low marginal coverage also persists as the cutoffs change.
This group is the largest under all \crn{thresholds.n_combinations} tested
settings. Table~\ref{tab:cutoff-main} separates changes to the coverage grouping
from changes to the large-set rule. Although the number of rows assigned to a
category varies, low marginal coverage remains a consistent feature of the
evaluated leaderboard across these settings.

\begin{table}[t]
\caption{Leaderboard categories under varied cutoffs. Counts use the low
marginal coverage cutoff of each setting. Ranges span the settings tested;
the low marginal coverage group is largest in every setting.}
\label{tab:cutoff-main}
\centering\small
\begin{tabular*}{\columnwidth}{@{\extracolsep{\fill}}lrr@{}}
\toprule
Varied cutoffs & Settings & Rows with low $M$ \\
\midrule
Coverage grouping & \crn{thresholds.n_regime_combinations} & \crn{thresholds.summary.regime_grid.regime_b.min}--\crn{thresholds.summary.regime_grid.regime_b.max} \\
Large-set rule & \crn{thresholds.n_guard_combinations} & \crn{thresholds.summary.guard_grid.regime_b.min} \\
\bottomrule
\end{tabular*}
\end{table}

The skeleton rows in Figure~\ref{fig:overview} give a concrete example of
reading coverage, set size, and label access together. In the NTU-60 to
Northwestern-UCLA case, the classifier transfers across capture setups and
action datasets. Among the five shared actions, Split, Source-Mondrian, and
Weighted leave the same action uncovered on every seed, giving
$W=\crn{derived.ntu2nucla.labelfree.worst_class}$. Source-Mondrian's separate
class thresholds therefore still leave an action entirely uncovered after
this transfer.

With target labels, the oracle's mean worst-class coverage is
$\crn{floor.ntu2nucla.K5.paper_oracle}$, matching the reference
$\crn{floor.ntu2nucla.K5.floor_mean}$ for the class sample sizes in this case.
PPI has similar coverage and prediction-set size to the oracle. ACP has higher
coverage together with sets containing nearly all five action labels. The
comparison shows the target labels and prediction-set sizes used to obtain
higher coverage. To examine the effect of label availability more directly,
we next hold one corruption condition fixed and vary its target-label budget.

\subsection{Target-Label Budget on One Corruption Condition}
\label{sec:labels}

On CIFAR-100 contrast severity three, we evaluate 0, 10, 25, and 50 target
labels per class. Larger budgets reuse the same 50 examples per class
available for calibration. The target oracle and ACP require target labels,
so their curves start at ten. Figure~\ref{fig:labelcost} shows how worst-class
coverage and normalized prediction-set size change with the budget.
The matched reference changes with the calibration size, and the target oracle
tracks it.

\begin{table}[t]
\caption{Mean paired worst-class coverage difference on CIFAR-100 contrast
severity three over ten seeds, PPI minus target oracle.}
\label{tab:budget}
\centering\footnotesize
\begin{tabular}{@{}lr@{}}
\toprule
Labels per class & Mean difference \\
\midrule
10 & $\crn{derived.label.ppi_minus_oracle.m10.diff_mean}$ \\
25 & $\crn{derived.label.ppi_minus_oracle.m25.diff_mean}$ \\
50 & $\crn{derived.label.ppi_minus_oracle.m50.diff_mean}$ \\
\bottomrule
\end{tabular}
\end{table}

In Table~\ref{tab:budget}, PPI averages lower worst-class coverage than the
target oracle at all three shared budgets. The mean difference is closest to
zero at 50 labels per class. ACP obtains higher coverage with much larger sets on this
condition.
Together, the experiments show why the interpretation depends on the
calibration target, the kind of shift, and the size of the resulting sets.

\section{Discussion}
\label{sec:discussion}

The experiments suggest that the same measured shortfall can call for different
changes to a method. The no-shift comparison, class-count study, and score comparison
point to three places to look.

\subsection{What the Results Reveal}

\paragraph{Why the no-shift comparison matters.}
A shared threshold can leave some classes with low coverage even without a
shift. By calibrating a threshold for each class, Source-Mondrian gives us a way
to see how much class-conditional coverage is lost after the source thresholds
are transferred. The reference accounts for the expected variation in the
empirical minimum, and the target oracle shows how the reference reads on the
same target examples. ImageNet and skeleton recognition extend this comparison
beyond CIFAR. Their target oracles follow the corresponding references while
several transferred source methods leave substantially lower class coverage.

\paragraph{Which classes matter as the label space grows.}
On many conditions the worst class already has little coverage with ten
classes. The selected conditions show another pattern. The gap can widen
when the newly available classes include classes that the method often misses.
This result comes from five selected conditions on one backbone. The measured
zero rates and family-level comparisons in Appendix~\ref{app:nested} show why
the same explanation need not apply throughout the grid.

\paragraph{When higher coverage narrows the decision.}
Changing the score can produce larger prediction sets. To judge whether an
apparent coverage gain helps a user, it is useful to compare coverage at a
given set size, especially in applications where each candidate requires review.

These findings motivate improving coverage for the classes that lose it under
shift and comparing those improvements at similar prediction-set sizes.

\subsection{Directions for Future Work}

One direction is to measure target-label requirements across a broader range
of shifts. The label-budget result here concerns one corruption condition.
Extending the comparison to noise, blur, contrast, and compression across
severities and backbones, with a matched reference for each budget, would show
how additional labels change class coverage and prediction-set size. Selecting
conditions by corruption type and severity before inspecting coverage, with
shared evaluation samples across methods and budgets, would help distinguish
consistent gains from condition-specific patterns. This would clarify when
target calibration helps, how many labels it requires, and where additional
labels bring diminishing gains.

A complementary direction is to compare methods at matched prediction-set
sizes and target-label budgets. Higher coverage can require users to review
more candidates, so this comparison would ask which methods protect the
least-covered classes when the review effort is similar. Curves of worst-class
coverage against mean set size, reported separately for each label budget,
would expose this trade-off. Thresholds would be chosen using calibration or
validation data, with target labels counted toward the budget and evaluation
examples held out.
These comparisons would show whether coverage advantages persist among
similarly sized sets and which methods gain most from additional labels.

Together, these directions would guide the choice of labeling budget and
calibration method when candidate lists must remain short.

\section{Conclusion}
\label{sec:conclusion}
pcpbench measures class-conditional coverage under shift alongside prediction-set
size and target-label access. The matched reference makes worst-class coverage
comparable across different class counts and sample sizes, and the comparison
without shift helps explain when source calibration fails to transfer. Together,
these measurements give future methods a concrete goal: improve coverage
for the classes most often missed while retaining small prediction sets.

\clearpage
\begin{figure*}[p]
\centering
\includegraphics[page=2,width=\textwidth,height=.90\textheight,keepaspectratio]{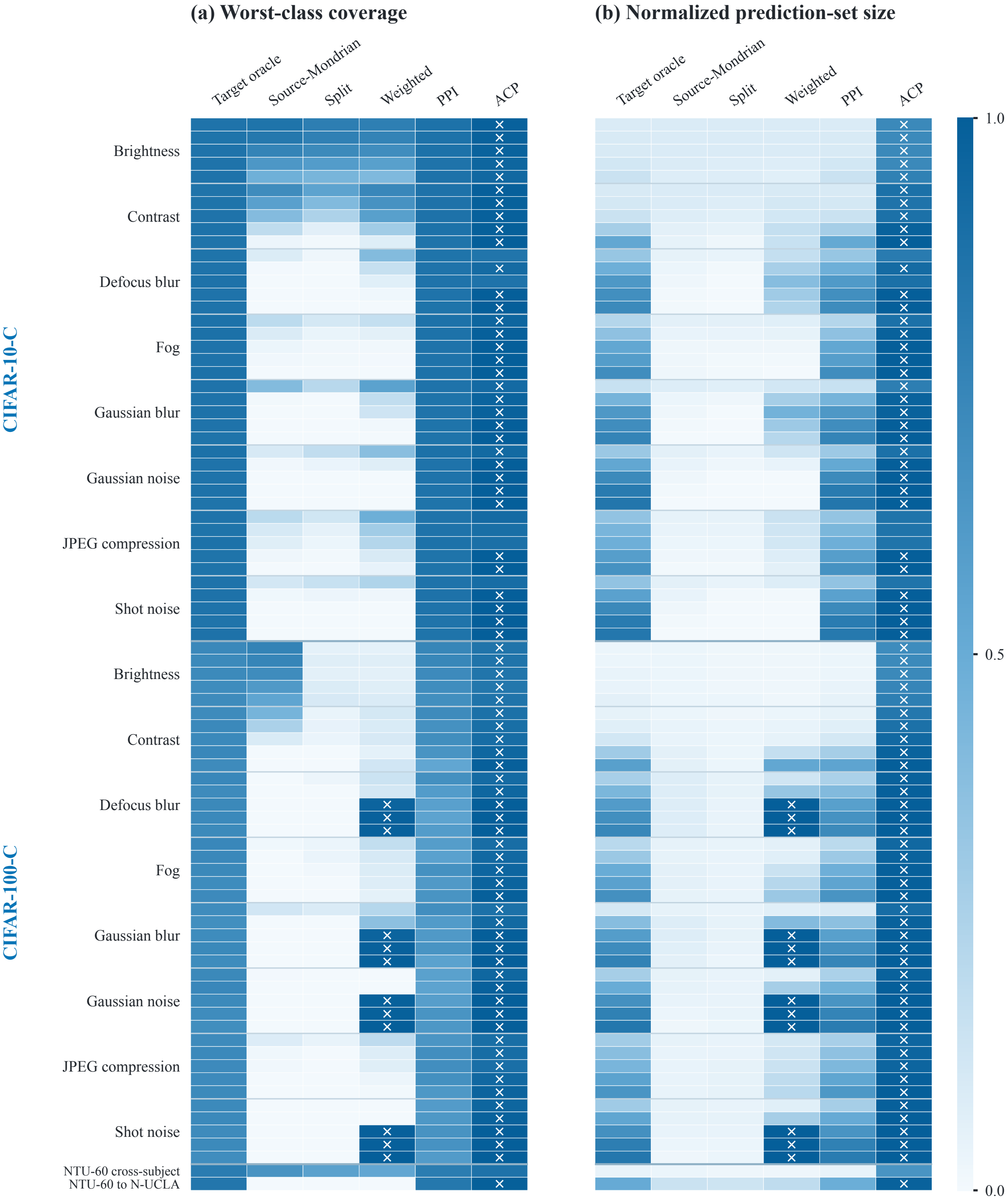}
\Description{Two aligned heatmaps list the same 82 shift conditions down the page
and six calibration methods across. The panels show worst-class coverage and
normalized prediction-set size. Crosses identify cases flagged for large sets.}
\caption{Full leaderboard. For each image corruption, severity increases
from one to five down the rows. The bottom two rows are the skeleton shifts.
Crosses mark method--condition pairs flagged by the large-set rule.}
\label{fig:overview}
\end{figure*}
\clearpage
\bibliographystyle{ACM-Reference-Format}
\bibliography{refs}

\appendix
\section{Evaluation Details and Matched Reference}
\label{sec:appendix}

\subsection{Data and Availability}

The scores, split metadata, code, and result rows are available at
\artifactlink{}, with a datasheet \citep{gebru2021datasheets}. The leaderboard
excludes three legacy caches. The data and checkpoints keep their original
access terms.

Target calibration and evaluation each use 500 examples per class on CIFAR-10-C
and 50 on CIFAR-100-C. Weighted and PPI use unlabeled scores from the evaluation
subset in the class-count study and the full target set in the leaderboard and
target-label budget experiments.

\subsection{Reference Calculation}
\label{app:reference}

Let $n$ and $m$ be calibration and evaluation counts per class. Under the
assumptions in Section~\ref{sec:reference}, the number of covered examples in
one class has a beta-binomial distribution with $m$ trials and shape parameters
$q=\lceil(n+1)(1-\alpha)\rceil$ and $n+1-q$. For cumulative distribution
function $F$, independence across classes gives
\begin{equation}
r=\frac{1}{m}\sum_{j=1}^{m}\bigl[1-F(j-1)\bigr]^K .
\label{eq:reference}
\end{equation}
If $q>n$, the reference threshold includes every label. For the unequal class
sizes of NTU to N-UCLA, take a product of class-specific
survival probabilities on the union of their coverage grids.
For an exactly valid class the chance of observing coverage below
$1-\alpha$ is $F(\lceil(1-\alpha)m\rceil-1)$. The fraction of classes below
the nominal coverage level reflects this sampling variation as well as any
coverage shortfall.

\subsection{No-Shift Evaluation and Reference Bands}
\label{app:noshift}

The \crn{no_shift.n_caches} available conditions (the 82 leaderboard conditions, 80 on
ViT-L/14, 10 on ImageNet-1k, and 3 legacy caches) share their source data by
dataset and backbone. We evaluate the legacy ViT-L/14 cache separately.
This gives \crn{derived.no_shift.n_distinct} distinct settings without shift.
We split source data within class and use the second half in place of the target.
For a seed mean the reference band has half-width $2\sigma/\sqrt{s}$ with
reference SD $\sigma$ and $s$ seeds. Table~\ref{tab:bands} gives Split the wider
$2\sigma$ band. These counts describe the evaluated settings and pairs.

\section{Additional Class-Count and Shift Results}

\subsection{Full-Grid and Selected-Condition Tables}

Tables~\ref{tab:allcache} and \ref{tab:perk} give the values behind the
class-count figures. On the five selected conditions at $K=100$, the mean
worst-class coverage of each method using zero target labels is below the
matched reference.

\begin{table}[H]
\caption{Full-grid worst-class coverage. Each backbone spans 40 corruption
conditions and five seeds. Parentheses give the share of condition and seed
combinations with zero worst-class coverage.}
\label{tab:allcache}
\centering\scriptsize
\setlength{\tabcolsep}{.65pt}
\begin{tabular}{@{}l*{8}{c}@{}}
\toprule
& \multicolumn{4}{c}{ViT-B/32} & \multicolumn{4}{c}{ViT-L/14} \\
\cmidrule(lr){2-5}\cmidrule(lr){6-9}
& 10 & 25 & 50 & 100 & 10 & 25 & 50 & 100 \\
\midrule
Matched reference & $.800$ & $.765$ & $.740$ & $.718$ & $.800$ & $.765$ & $.740$ & $.718$ \\
\midrule
Oracle & $.800$ {\scriptsize(.00)} & $.759$ {\scriptsize(.00)} & $.743$ {\scriptsize(.00)} & $.714$ {\scriptsize(.00)} & $.814$ {\scriptsize(.00)} & $.758$ {\scriptsize(.00)} & $.739$ {\scriptsize(.00)} & $.713$ {\scriptsize(.00)} \\
Source-Mondrian & $.161$ {\scriptsize(.52)} & $.119$ {\scriptsize(.65)} & $.111$ {\scriptsize(.67)} & $.101$ {\scriptsize(.69)} & $.146$ {\scriptsize(.54)} & $.110$ {\scriptsize(.61)} & $.096$ {\scriptsize(.66)} & $.098$ {\scriptsize(.70)} \\
Split & $.146$ {\scriptsize(.54)} & $.082$ {\scriptsize(.60)} & $.053$ {\scriptsize(.62)} & $.018$ {\scriptsize(.68)} & $.134$ {\scriptsize(.52)} & $.052$ {\scriptsize(.61)} & $.023$ {\scriptsize(.72)} & $.003$ {\scriptsize(.89)} \\
Weighted & $.353$ {\scriptsize(.28)} & $.321$ {\scriptsize(.27)} & $.541$ {\scriptsize(.04)} & $.677$ {\scriptsize(.00)} & $.389$ {\scriptsize(.17)} & $.364$ {\scriptsize(.15)} & $.551$ {\scriptsize(.05)} & $.596$ {\scriptsize(.12)} \\
PPI & $.236$ {\scriptsize(.34)} & $.075$ {\scriptsize(.59)} & $.025$ {\scriptsize(.78)} & $.001$ {\scriptsize(.93)} & $.257$ {\scriptsize(.28)} & $.077$ {\scriptsize(.50)} & $.026$ {\scriptsize(.73)} & $.001$ {\scriptsize(.94)} \\
ACP & $.971$ {\scriptsize(.00)} & $.962$ {\scriptsize(.00)} & $.954$ {\scriptsize(.00)} & $.946$ {\scriptsize(.00)} & $.974$ {\scriptsize(.00)} & $.968$ {\scriptsize(.00)} & $.959$ {\scriptsize(.00)} & $.948$ {\scriptsize(.00)} \\
 
\bottomrule
\end{tabular}
\end{table}
\begin{table}[H]
\caption{Mean worst-class coverage over five seeds on five selected ViT-B/32
conditions.}
\label{tab:perk}
\centering\footnotesize
\setlength{\tabcolsep}{3pt}
\begin{tabular*}{\columnwidth}{@{\extracolsep{\fill}}lrrrr@{}}
\toprule
& $K=10$ & $K=25$ & $K=50$ & $K=100$ \\
\midrule
Matched reference & $.800$ & $.765$ & $.740$ & $.718$ \\
\midrule
Oracle & $.798$ & $.770$ & $.742$ & $.724$ \\
Source-Mondrian & $.630$ & $.468$ & $.434$ & $.414$ \\
Split & $.558$ & $.296$ & $.175$ & $.053$ \\
Weighted & $.663$ & $.390$ & $.244$ & $.125$ \\
PPI & $.682$ & $.262$ & $.083$ & $.007$ \\
ACP & $.969$ & $.928$ & $.903$ & $.884$ \\
 
\bottomrule
\end{tabular*}
\end{table}

\subsection{Nested Decomposition}
\label{app:nested}

Let $a$ be worst-class coverage at $K=10$, $b$ the minimum over the same
ten classes at $K=100$, and $c$ worst-class coverage across all 100 classes.
The same-classes contribution is $b-a$. The added-classes contribution is
$(c-b)-(r_{100}-r_{10})$. Their sum is the change in the worst-class coverage
gap. Table~\ref{tab:nested} gives estimates on the selected conditions.
The no-shift comparison uses \crn{nested.noshift.vitb.n_views} views of source
data per backbone.

\begin{table}[H]
\caption{Mean nested contributions over \crn{nested.n_seeds} seeds on the five
selected conditions. NS denotes the no-shift mean.}
\label{tab:nested}
\centering\footnotesize
\setlength{\tabcolsep}{2pt}
\begin{tabular*}{\columnwidth}{@{\extracolsep{\fill}}lrrrr@{}}
\toprule
& Same & NS & Added & NS \\
\midrule
Oracle & $-.004$ & $+.003$ & $+.002$ & $-.011$ \\
Source-Mondrian & $+.010$ & $+.007$ & $-.117$ & $+.001$ \\
Split & $+.015$ & $-.030$ & $-.306$ & $-.418$ \\
Weighted & $-.010$ & $-.027$ & $-.323$ & $-.419$ \\
PPI & $-.306$ & $-.324$ & $-.141$ & $-.278$ \\
ACP & $-.042$ & $-.063$ & $+.044$ & $+.041$ \\
 
\bottomrule
\end{tabular*}
\end{table}

On the full grid, coverage at zero or one limits at least half the estimates
in \crn{derived.nested.family.n_bound} of \crn{nested.family.size} comparisons
across five methods, two contributions, and two backbones.

\subsection{Cross-Dataset Comparison}
\label{sec:corroboration}
\label{app:vitl}

Tables~\ref{tab:delta} and~\ref{tab:vitl} match corruption and severity across
datasets that differ in labels, difficulty, and class sample sizes. The matched
reference falls by $\crn{derived.crossdataset.reference_decline}$. The filter
excludes a pair if either row has $W\geq0.99$ and $R\geq0.90$. Some pairs with
large Weighted sets remain because $W<0.99$. ACP declines by less than the
reference with sets that hold at least $\crn{derived.delta.acp.info_min_set_over_k}$
of the labels on ViT-B/32 and $\crn{derived.vitl.acp.info_min_set_over_k}$ on ViT-L/14.

\begin{table}[H]
\caption{ViT-B/32 change in worst-class coverage from CIFAR-10-C to
CIFAR-100-C. All pairs uses 40 pairs per method; $n$ counts pairs after filtering.}
\label{tab:delta}
\centering\footnotesize
\begin{tabular}{@{}lrrr@{}}
\toprule
Method & $n$ & Filtered & All pairs \\
\midrule
ACP & 18 & $-0.044$ & $-0.025$ \\
PPI & 40 & $-0.228$ & $-0.228$ \\
Oracle & 40 & $-0.151$ & $-0.151$ \\
Split & 40 & $-0.124$ & $-0.124$ \\
Source-Mondrian & 40 & $-0.063$ & $-0.063$ \\
Weighted & 35 & $+0.004$ & $+0.128$ \\
 
\bottomrule
\end{tabular}
\end{table}
\begin{table*}[!t]
\caption{Filtered change in worst-class coverage from CIFAR-10-C to
CIFAR-100-C for both backbones. Same filter as Table~\ref{tab:delta}.}
\label{tab:vitl}
\centering\normalsize
\renewcommand{\arraystretch}{1.16}
\begin{tabular*}{.80\textwidth}{@{\extracolsep{\fill}}lrr@{}}
\toprule
Method & ViT-L/14 & ViT-B/32 \\
\midrule
ACP & $-0.058$ & $-0.044$ \\
PPI & $-0.222$ & $-0.228$ \\
Split & $-0.169$ & $-0.124$ \\
Oracle & $-0.157$ & $-0.151$ \\
Source-Mondrian & $-0.082$ & $-0.063$ \\
Weighted & $+0.005$ & $+0.004$ \\
 
\bottomrule
\end{tabular*}
\end{table*}

\subsection{ImageNet, Clustered Conformal, and Skeleton Conditions}
\label{app:imagenet}
\label{app:clustered}

Section~\ref{sec:controlled} discusses the six-method ImageNet-1k comparison.
Table~\ref{tab:imagenet} additionally reports the fraction of classes below the
nominal coverage level, normalized prediction-set size, and the supplementary
clustered result on the same condition--backbone pairs.

\begin{table}[H]
\caption{ImageNet-1k and ImageNet-C coverage and prediction-set size. $M$ is
marginal coverage, $W$ worst-class coverage, $F$ the fraction of classes below
the nominal coverage level, and $S$ and $R$ are mean and normalized set size. $R$ averages the displayed row shares, which
are rounded before averaging.}
\label{tab:imagenet}
\centering\footnotesize
\setlength{\tabcolsep}{3pt}
\begin{tabular}{@{}lrrrrr@{}}
\toprule
Method & $M$ & $W$ & $F$ & $S$ & $R$ \\
\midrule
Split & $0.838$ & $0.000$ & $0.523$ & $5.9$ & $0.006$ \\
Source-Mondrian & $0.820$ & $0.314$ & $0.695$ & $13.9$ & $0.016$ \\
PPI & $0.885$ & $0.471$ & $0.502$ & $21.9$ & $0.022$ \\
Oracle & $0.923$ & $0.559$ & $0.306$ & $34.0$ & $0.033$ \\
Weighted & $0.906$ & $0.102$ & $0.315$ & $117.0$ & $0.118$ \\
ACP & $0.936$ & $0.592$ & $0.228$ & $794.2$ & $0.794$ \\
\midrule
Clustered (supplementary) & $0.822$ & $0.104$ & $0.669$ & $12.7$ & $0.014$ \\
 
\bottomrule
\end{tabular}
\end{table}

Clustered conformal splits its source examples between finding clusters and
calibrating thresholds \citep{ding2023classconditional}. It skips clustering
on \crn{clustered.rerun.n_skipped} of \crn{clustered.rerun.n_datasets} conditions.
Table~\ref{tab:clustered} shows the class-count results. The matched reference
uses all 50 calibration examples per class. The skeleton case is discussed in
Section~\ref{sec:regimes}.

\begin{table}[H]
\caption{Mean worst-class coverage for clustered conformal. Parentheses give
the share of zero values across the full grid.}
\label{tab:clustered}
\centering\footnotesize
\setlength{\tabcolsep}{2pt}
\begin{tabular*}{\columnwidth}{@{\extracolsep{\fill}}lrrrr@{}}
\toprule
& $K=10$ & $K=25$ & $K=50$ & $K=100$ \\
\midrule
Reference & $.800$ & $.765$ & $.740$ & $.718$ \\
\midrule
Five moderate & $.564$ & $.454$ & $.487$ & $.387$ \\
All ViT-B/32 & $.148$ {\scriptsize(.53)} & $.116$ {\scriptsize(.63)} & $.120$ {\scriptsize(.65)} & $.096$ {\scriptsize(.69)} \\
All ViT-L/14 & $.137$ {\scriptsize(.52)} & $.106$ {\scriptsize(.59)} & $.101$ {\scriptsize(.63)} & $.097$ {\scriptsize(.67)} \\
 
\bottomrule
\end{tabular*}
\end{table}

\section{Scoring Rules and Prediction-Set Size}
\label{app:board}

\subsection{Leaderboard and Score Comparison}

Figure~\ref{fig:overview} pairs the full coverage and prediction-set size matrices.
Among the \crn{regime.floor_rule.regime_a.oracle_cifar100c.n_rows} CIFAR-100-C
target oracle rows with $M\geq0.85$ and $W<0.80$,
\crn{derived.oracle.cifar100c.n_within_two_se} fall within their matched
reference band. Of the \crn{aps.n_rows_with_twin} leaderboard rows with APS
counterparts, \crn{aps.n_same_regime} keep the same coverage category and
\crn{aps.n_twins_demoted} are flagged under APS. Categories are read from the
reported coverage values. The large-set rule uses unrounded values.

\subsection{Threshold and Severity Checks}
\label{app:monotonicity}

Table~\ref{tab:cutoff-main} summarizes the checks that vary the grouping
cutoffs and the large-set rule separately. After dropping cases with
$W\geq0.99$ and $R\geq0.90$, the
severity check flags \crn{derived.monotonicity.n_violations} increases in
worst-class coverage larger than $\crn{derived.monotonicity.tolerance}$ between
successive levels.

\section{Changes From the Reviewed Version}
\label{app:changes}

The matched reference replaces the earlier use of raw coverage declines and
nominal-coverage comparisons for the target oracle. The revision adds the
full-grid, no-shift, nested, score, cutoff, and clustered conformal results.

ACP gives all labels except its top label the same audited probability.
The released implementation breaks those ties randomly per example.
Table~\ref{tab:acp-revision} compares it with the reviewed implementation,
which ordered tied labels deterministically.

\begin{table}[H]
\caption{Selected ACP results before and after random tie-breaking.
Coverage columns refer to worst-class coverage unless stated otherwise.}
\label{tab:acp-revision}
\centering\footnotesize
\setlength{\tabcolsep}{3pt}
\begin{tabular}{@{}lrr@{}}
\toprule
Measurement & Reviewed & Current \\
\midrule
Selected conditions, $K=10$ & \crn{reviewed.sweep.acp.K10.mean} & \crn{sweep.per_k.acp.K10.mean} \\
Selected conditions, $K=100$ & \crn{reviewed.sweep.acp.K100.mean} & \crn{sweep.per_k.acp.K100.mean} \\
Pairs below band, $K=100$ & \crn{reviewed.ksweep_all.K100.acp.n_below} & \crn{ksweep_all.K100.acp.n_below} \\
Pairs above band, $K=100$ & \crn{reviewed.ksweep_all.K100.acp.n_above} & \crn{ksweep_all.K100.acp.n_above} \\
Filtered cross-dataset decline & \crn{reviewed.delta.acp.info.magnitude} & \crn{derived.delta.acp.informative.magnitude} \\
Budget of 10 labels per class & \crn{reviewed.label.acp.m10.mean} & \crn{sweep.label.acp.m10.mean} \\
Budget of 50 labels per class & \crn{reviewed.label.acp.m50.mean} & \crn{sweep.label.acp.m50.mean} \\
ImageNet-1k mean & \crn{reviewed.imagenet.acp.worst_class} & \crn{derived.imagenet.acp.worst_class} \\
Leaderboard $W\geq 0.80$, unflagged & \crn{reviewed.counts.recovered} & \crn{thresholds.default_counts.recovered} \\
Leaderboard $M\geq 0.85, W<0.80$, unflagged & \crn{reviewed.counts.regime_a} & \crn{thresholds.default_counts.regime_a} \\
Leaderboard flagged & \crn{reviewed.counts.demoted} & \crn{thresholds.default_counts.demoted} \\
Severity violations, all methods & \crn{reviewed.monotonicity.n_violations} & \crn{derived.monotonicity.n_violations} \\
\bottomrule
\end{tabular}
\end{table}

\end{document}